\documentclass[10pt,twocolumn,letterpaper]{article}
\usepackage[pagenumbers]{cvpr}

\usepackage{bm}
\usepackage{multirow}
\usepackage{algorithm}
\usepackage{algorithmic}
\usepackage{colortbl}

\definecolor{cvprblue}{rgb}{0.21,0.49,0.74}
\usepackage[breaklinks,colorlinks,allcolors=cvprblue]{hyperref}
\definecolor{ratergreen}{RGB}{22,140,128}
\definecolor{raterlight}{RGB}{221,243,239}
\definecolor{visrefred}{RGB}{231,111,81}
\definecolor{softgray}{RGB}{102,116,125}
\definecolor{rowgray}{RGB}{232,232,232}
\newcommand{\method}{\textsc{EviScale}\xspace}
\newcommand{\vect}[1]{\bm{#1}}
\newcommand{\relu}[1]{\left[#1\right]_{+}}
\newcommand{\best}[1]{\textbf{#1}}

\title{EviScale: Dynamic Visual Refocusing for Test-Time Scaling\\
in Multimodal Reasoning}

\author{
Xianming Hu$^{1,*}$ \quad Yihong Huang$^{1,*}$ \quad Jingyang Chen$^{2,*,\dagger}$ \quad Jiaao Yu$^{1}$ \quad Jiaxiang Li$^{1}$\\
Yihe Liu$^{1}$ \quad Yijun Shen$^{1}$ \quad Shaojie Zhang$^{3}$ \quad Pei Fu$^{3,\dagger}$\\[0.4em]
$^{1}$East China Normal University \quad $^{2}$Fudan University \quad $^{3}$MiLM Plus, Xiaomi Inc
}

\begin{document}
\maketitle
\begingroup\renewcommand\thefootnote{}\begin{NoHyper}%
\footnotetext{$^{*}$Equal contribution.\quad $^{\dagger}$Corresponding author.}%
\end{NoHyper}\endgroup

\begin{abstract}
Scaling test-time computation by extending the textual reasoning process has
substantially improved multimodal large reasoning models on complex visual
reasoning tasks. However, as the reasoning trajectory grows, the influence of
the initial visual tokens gradually diminishes, causing the model to drift away
from the visual input and rely increasingly on linguistic priors. Recent
training-free visual refocusing methods alleviate this problem by reinjecting
visual tokens that are semantically relevant to the current reasoning context.
Despite their effectiveness, existing methods typically use a fixed evidence
budget at each refocusing step, overlooking how the relevant visual content and
its required scale change with the reasoning state. Excess visual evidence
increases token usage and may introduce distracting information. To this end, we propose
\textbf{EviScale}, a training-free dynamic visual evidence scaling framework.
\method extracts \textit{visual raters} from the continuously evolving
reasoning trace in real time, using them as dynamic signals that characterize
the model's current visual demands. Guided by these raters, \method
progressively selects relevant yet complementary visual evidence through a
redundancy-aware coverage objective, and selects a state-dependent budget where
marginal coverage gains begin to saturate. Experiments on three
visual benchmarks demonstrate that \method consistently outperforms existing
test-time scaling methods, reinjecting only \textbf{2.1\%} of visual tokens
per reasoning step on average while improving accuracy by up to \textbf{8.6\%}.
\end{abstract}

\section{Introduction}

\begin{figure}[t]
  \centering
  \includegraphics[width=\columnwidth]{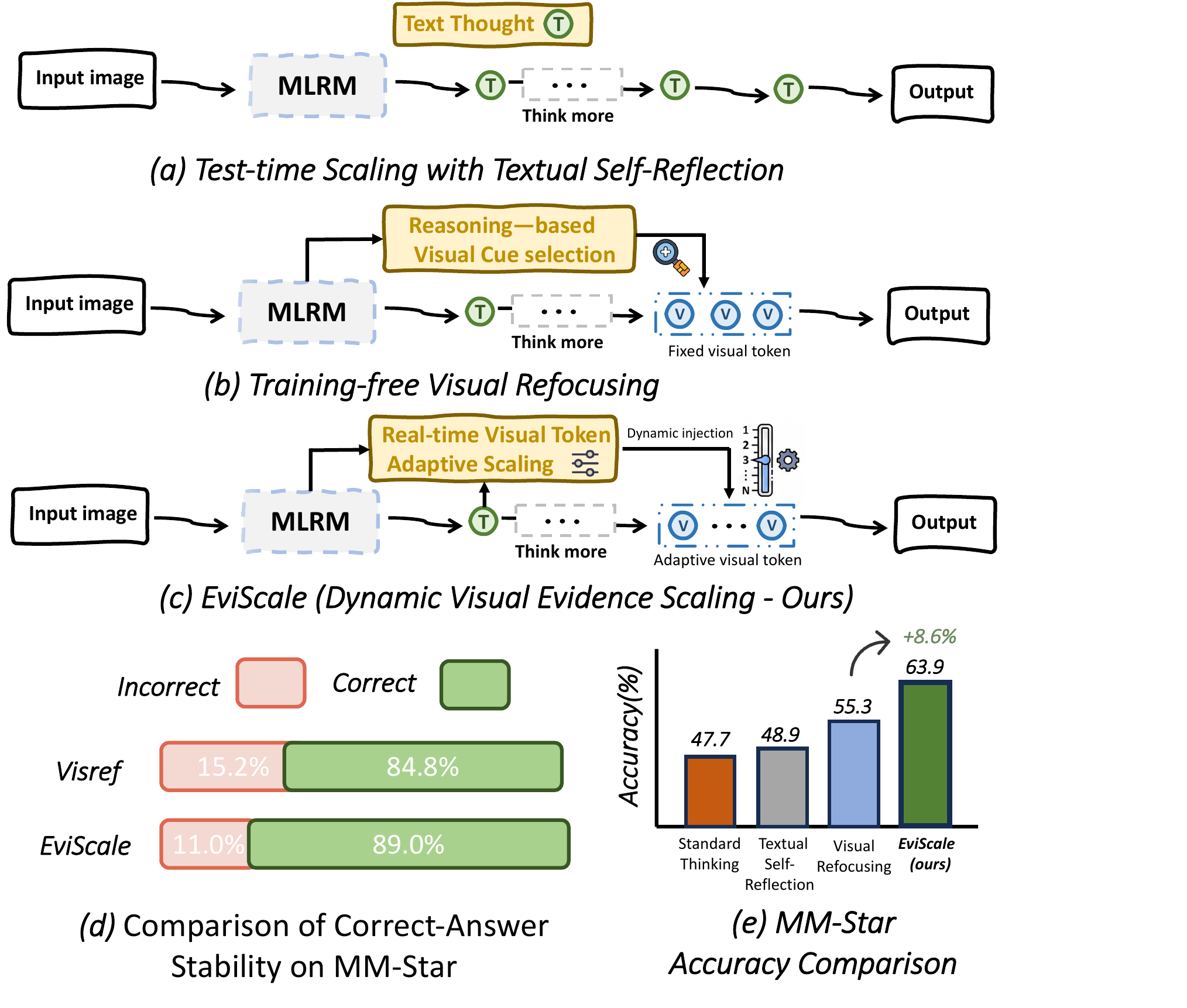}
  \caption{\textbf{Paradigm comparison of \method and existing test-time
  scaling methods.} (a) Textual self-reflection extends textual reasoning
  while attention to the visual input gradually diminishes. (b) Visual
  refocusing methods reinject relevant visual tokens using a predefined fixed
  budget, but can introduce redundant or distracting information. (c) \method
  dynamically selects and reinjects the visual cues required by the current
  reasoning state. (d) On MM-Star (InternVL3.5-8B), we evaluate correct-answer
  stability after visual refocusing on the 820 samples initially answered
  correctly by our reproduced Standard Thinking (ST) baseline. (e) Accuracy comparison on MM-Star using
  SAIL-VL2-8B.}
  \label{fig:teaser}
\end{figure}

Multimodal large reasoning models (MLRMs) have recently extended the success of
Chain-of-Thought (CoT) reasoning from language to vision-language problems
\cite{wan2026srpo,yan2026position,team2026qwen3,zhang2023multimodal,xu2025llava}. By generating explicit reasoning
trajectories before producing an answer, they can devote additional test-time
compute to challenging mathematical, diagrammatic, and scientific tasks
\cite{yan2026videochat,shi2026mathcanvas,tian2026unigen,wei2026mirage}. This paradigm has led to substantial gains
without requiring a larger model at inference time, establishing test-time
scaling as an important route toward stronger multimodal intelligence.

Longer reasoning, however, does not guarantee better visual grounding. As the
textual trajectory expands, visual tokens are progressively diluted by the
growing language context, and later decisions may rely more heavily on language
priors than on the image itself \cite{chung2025don}. A model can consequently produce a fluent and
logically coherent derivation from an incorrect visual premise. This behavior
reveals a fundamental mismatch in current multimodal reasoning: perception is
performed primarily at the beginning, whereas reasoning continues to evolve
for hundreds or thousands of tokens. In contrast, effective visual reasoning
requires a feedback loop in which the current reasoning state determines what
must be inspected next, and newly acquired visual evidence in turn corrects or
refines the reasoning process.

Existing studies address this problem through model training or additional
test-time computation. QwenLookAgain and Look-Back train models to perform
explicit or implicit image revisiting during reasoning~\cite{chu2025qwen,yang2026look},
whereas Pixel Reasoner and Chain-of-Focus acquire fine-grained evidence through
learned visual operations~\cite{wang2025pixel,zhang2025chain}. Although effective,
these approaches generally require additional training, specialized
supervision, or external visual tools, which limits direct application to
existing MLRMs.

Training-free test-time approaches provide a more flexible alternative. Textual
scaling extends self-reflection or reasoning without reacquiring image evidence,
so visual influence continues to decay (Figure~\ref{fig:teaser}(a)). Visual
refocusing instead restores image access during generation. VisRef~\cite{ghosal2026visref}
selects reasoning-relevant visual tokens but assigns a fixed evidence budget
at each refocusing step (Figure~\ref{fig:teaser}(b)). It therefore selects
\emph{which} evidence to retrieve while fixing \emph{how much} to return.

This leads to our central question: \emph{at a refocusing step, which visual
evidence supports the evolving reasoning state, and how many tokens are
sufficient?} Fixed-budget refocusing follows a one-size-fits-all allocation:
it reinjects the same number of visual tokens despite changing evidence needs.
Our empirical analysis shows the risk of unnecessary reinjection. Among the
820 MM-Star questions initially answered correctly by our reproduced
Standard Thinking (ST) baseline with InternVL3.5-8B (Figure~\ref{fig:teaser}(d)),
VisRef overturns $15.2\%$ of these answers, compared with $11.0\%$ for
\method. These results motivate controlling both the content and amount of
evidence returned at each refocusing step.

These observations motivate treating visual evidence as a state-dependent
test-time resource: both its content and its scale should evolve with the
reasoning process. We therefore propose \method, a training-free framework for
adaptive visual evidence allocation (Figure~\ref{fig:teaser}(c)). At each refocusing step, \method extracts \emph{visual raters} from the current
reasoning trace to locate the parts most closely linked to the image. Guided
by these cues, it selects complementary image tokens that support the current
reasoning while limiting redundant evidence. A scale-free coverage--cost
criterion then determines how many of those tokens to reinject, favoring
distinct support without prescribing a fixed budget. The returned evidence
informs the next reasoning step, creating a feedback loop between reasoning
and perception. \method uses frozen MLRM representations without training
or external tools.

We evaluate \method on MathVision, MathVista, and MM-Star with InternVL3.5-8B,
Qwen3-VL-8B, and SAIL-VL2-8B. \method outperforms existing test-time scaling
methods for every model and benchmark evaluated, with a maximum absolute
accuracy gain of $8.6\%$ over VisRef. Notably, these gains come with far less
visual evidence. On InternVL3.5-8B, \method reinjects only
$1.48\%$--$2.71\%$ of visual tokens per refocusing step on
average, compared with VisRef's fixed $30\%$, a $91.0\%$--$95.1\%$
reduction; MM-Star accuracy simultaneously rises from $63.1\%$ to $67.8\%$.
In addition, on a 150-question MM-Star subset, \method achieves higher
end-to-end inference efficiency: per-question runtime falls from $20.00$ to
$16.18$ seconds, a $19.1\%$ reduction (Table~\ref{tab:efficiency}).

Our contributions are summarized as follows.
\begin{itemize}
  \item We reveal that visual evidence demand varies across reasoning states:
  fixed-budget refocusing can introduce redundant evidence and
  even overturn initially correct predictions. Thus, we formulate
  visual test-time scaling as a reasoning-state-dependent evidence allocation
  problem that adapts both evidence content and budget.
  \item We characterize visual demand from the evolving reasoning trace,
  organize complementary evidence through visual-rater-guided,
  redundancy-aware coverage, and use a scale-free coverage--cost criterion
  to dynamically allocate the visual budget.
  \item We evaluate \method on three benchmarks (MathVista, MM-Star, and
  MathVision) and three state-of-the-art MLRMs (InternVL3.5-8B,
  Qwen3-VL-8B, and SAIL-VL2-8B). It
  consistently outperforms existing test-time scaling methods while
  substantially reducing visual-token reinjection and achieving lower
  measured end-to-end latency.
\end{itemize}

\begin{figure*}[!t]
  \centering
  \includegraphics[width=0.99\textwidth]{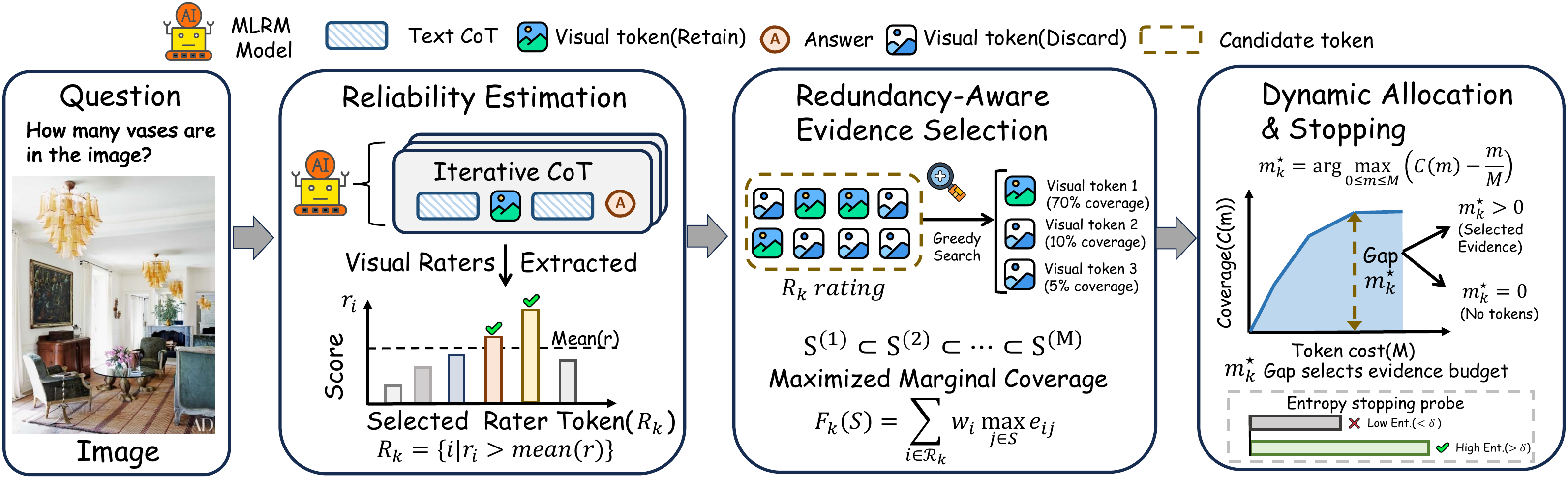}
  \caption{\textbf{Overview of \method.} For clarity, we illustrate a single
  visual-refocusing step and use $k$ to denote the current reasoning step.
  Given an image-question pair, \method first generates an intermediate
  reasoning trace and extracts visual raters whose visual responses exceed the
  step-wise average as a proxy for visual relevance. Guided
  by these raters, \method progressively constructs visual evidence subsets
  according to redundancy-aware marginal coverage gains. Finally, \method
  determines the adaptive budget from the gap between coverage and normalized
  token use, then reinjects the selected evidence into the next reasoning step.
  Reasoning terminates when the
  answer entropy falls below the threshold; otherwise, the process continues.}
  \label{fig:method}
\end{figure*}

\section{Related Work}

\paragraph{Test-Time Scaling in Reasoning Models.}
Test-time scaling allocates additional inference compute without changing model
parameters~\cite{snell2024scaling}. Existing approaches differ in where this
compute is spent. For a single reasoning trajectory,
s1~\cite{muennighoff2025s1} uses budget forcing to prevent premature stopping
and continue generation within a prescribed token budget, whereas
L1~\cite{aggarwal2025l1} learns a length-conditioned policy to control the
reasoning trace. Thinking-optimal scaling~\cite{yang2026towards} further
adapts reasoning effort to the available compute. Another family generates
multiple candidate trajectories: self-consistency samples diverse reasoning
paths and aggregates their answers~\cite{wang2023selfconsistency}, while
compute-optimal inference allocates generation and verification
effort~\cite{snell2024scaling}. Inspired by advances such as
DeepSeek-R1~\cite{guo2025deepseek}, recent MLRMs extend long-form CoT to
image-grounded tasks~\cite{deng2025openvlthinker,yang2025r1,wang2025internvl3,yin2025sail}.
Yet these strategies primarily increase textual generation or answer
aggregation. As reasoning grows, the initial visual input can lose influence,
increasing reliance on language priors and weakening visual
grounding~\cite{liu2025more,chu2025qwen}.

\paragraph{Visual Refocusing in MLRMs.}
Recent visual refocusing methods revisit image evidence during generation to
counter declining visual grounding in long reasoning chains~\cite{chu2025qwen,yang2026look,ghosal2026visref}.
QwenLookAgain~\cite{chu2025qwen} trains reflection over both vision and text to
route visual tokens into later reasoning; Look-Back~\cite{yang2026look} trains
implicit re-attention to the original image without adding tokens. Other
methods call visual tools to crop or zoom image regions or select video frames
before continuing reasoning. VisualToolAgent~\cite{huang2025visualtoolagent}
selects and combines tools by question; Pixel Reasoner~\cite{wang2025pixel}
learns zoom-in and frame-selection actions; and
Chain-of-Focus~\cite{zhang2025chain} uses supervised fine-tuning and
reinforcement learning to progressively locate and magnify relevant regions.
These methods restore visual access but require training or extra visual
operations.

This has motivated training-free methods. For example, See It, Say It,
Sorted~\cite{zhang2026seeit} maintains a textual evidence pool that a visual
decider expands from the image when needed. VisRef~\cite{ghosal2026visref}
reinjects a fixed-budget subset of original image tokens, balancing CoT
relevance and diverse visual coverage. LPAVR~\cite{wang2026lpavr} uses
verified lookahead tokens to predict the next visual focus and switches to
lookahead-selected evidence when historical evidence does not cover it.

Overall, these methods improve models' access to visual evidence during
reasoning, but rarely adapt evidence content and reinjection scale jointly to
the reasoning state. In contrast, \method treats visual evidence as a
state-dependent test-time resource: the current reasoning state guides evidence
selection and budget allocation, forming a feedback loop between perception
and reasoning without model fine-tuning or external visual tools.

\section{Methodology}

We propose \method, a training-free dynamic visual evidence scaling framework
that allocates visual evidence according to the evolving reasoning state. As
illustrated in Figure~\ref{fig:method}, \method first extracts visual raters
from the current CoT as a proxy for visual relevance. Guided
by these raters, it incrementally selects relevant and complementary visual
tokens through a redundancy-aware coverage objective, and then uses a
scale-free coverage--cost criterion to determine how many tokens to reinject
at the current refocusing step. The selected evidence is reinserted into the
reasoning context. We describe the problem formulation and each component in
detail below.

\subsection{Problem Formulation}

Consider a multimodal reasoning trajectory with intermediate textual states
$z_1,\ldots,z_K$, and let $V=\{1,\ldots,N\}$ index the available visual tokens.
Beyond deciding how many text tokens to generate, a model may
allocate visual computation by choosing a subset $S_k\subseteq V$ to revisit at
state $z_k$. Standard thinking uses $S_k=\varnothing$, while fixed-budget
refocusing uses a predetermined number of tokens whenever an intervention
occurs. More generally, visual test-time scaling can be written as the
state-wise allocation problem
\begin{equation}
  S_k^\star=\arg\max_{S\subseteq V}
  \left[U(S\mid z_k)-\lambda_k|S|\right],
  \label{eq:idealallocation}
\end{equation}
where $U(S\mid z_k)$ denotes the grounding utility of evidence $S$ for the
current reasoning state and $\lambda_k$ is its unit cost. At a refocusing step, this view separates which evidence is useful from how much
evidence justifies its context cost. Equation~\eqref{eq:idealallocation} cannot be optimized directly at test time.
The utility of an intervention is only known after the final answer is produced,
and enumerating all visual subsets is combinatorial. We therefore use a
tractable coverage objective to select visual evidence and a coverage--cost
criterion to allocate its budget.

Given an image-text input $x=[I,T]$, an MLRM encodes $I$ into $N$ projected
visual tokens $H_v=[\vect{v}_1;\ldots;\vect{v}_N]\in\mathbb{R}^{N\times d}$
and generates a reasoning trace $z$ followed by answer $y$. At refocusing step
$k$, let $H_k=[\vect{t}_1;\ldots;\vect{t}_L]\in\mathbb{R}^{L\times d}$ denote
the decoder-input embeddings of the current CoT chunk. Using $(H_v,H_k)$, we
adaptively determine the composition and size of
$S_k\subseteq V$ and reinject the
corresponding visual tokens $\{\vect{v}_j:j\in S_k\}$.

\subsection{Visual Rater Extraction}

Not every token in a reasoning trace provides an equally reliable reference
for retrieving visual evidence. Besides visual judgments, a CoT chunk contains
connective expressions, intermediate computations, and conclusions that no
longer require image support. Treating all tokens equally can therefore make
evidence selection follow visually uninformative content. We instead extract
\emph{visual raters} from every newly generated CoT chunk as an online signal
of visual relevance in the current reasoning state.

The projected visual tokens $H_v\in\mathbb R^{N\times d}$ and current reasoning
embeddings $H_k\in\mathbb R^{L\times d}$ lie in the same language-model space.
After row-wise $\ell_2$ normalization, their cross-modal link is
\begin{equation}
  A_{ji}=\bar{\vect{v}}_j^{\top}\bar{\vect{t}}_i,
  \label{eq:affinity}
\end{equation}
where $A_{ji}$ measures the cross-modal similarity between visual token $j$
and reasoning token $i$. Because some image regions respond broadly, we
normalize each visual token's response over the current CoT:
\begin{equation}
  p(i\mid j)=
  \frac{\exp(A_{ji})}{\sum_{\ell=1}^{L}\exp(A_{j\ell})}.
  \label{eq:visualresponse}
\end{equation}
We then average the response received by each reasoning token over all visual
positions,
\begin{equation}
  r_i=\frac{1}{N}\sum_{j=1}^{N}p(i\mid j).
  \label{eq:rater}
\end{equation}
A large $r_i$ means that token $i$ receives a stronger relative response from
the visual tokens. We use this response as a proxy for the visual relevance of
each reasoning token.

Since each $p(\cdot\mid j)$ is a probability distribution, $\sum_i r_i=1$ and
$\operatorname{mean}(\vect r)=1/L$. We retain only reasoning positions whose
visual response exceeds this step-wise average:
\begin{equation}
  \mathcal R_k=\{i\mid r_i>\operatorname{mean}(\vect r)\}.
  \label{eq:raterset}
\end{equation}
This parameter-free rule adapts to each reasoning chunk without assuming that a
predefined token type must be visually important. Non-uniform responses retain
tokens with higher visual response scores, whereas a uniform response produces
an empty rater set. The retained scores are normalized into $w_i$ in
Eq.~\eqref{eq:evidence}, so higher-scoring raters receive greater weight during
evidence selection.

\begin{algorithm}[t]
\caption{EviScale visual evidence scaling}
\label{alg:eviscale}
\begin{algorithmic}[1]
\REQUIRE Visual tokens $H_v$, image-text input $x$, cap $M$, entropy threshold
$\delta_{\mathrm{entropy}}$, $K_{\max}$
\STATE Initialize multimodal context $c_1\leftarrow x$
\FOR{$k=1$ to $K_{\max}$}
  \STATE Generate reasoning chunk $z_k\sim\pi_\theta(\cdot\mid c_k)$
  \STATE Extract current reasoning embeddings $H_k$ from $z_k$
  \STATE Compute raters $\mathcal R_k$ with Eqs.~\eqref{eq:affinity}--\eqref{eq:raterset}
  \IF{$\mathcal R_k=\varnothing$}
    \STATE $m_k^\star\leftarrow0$, $S_k\leftarrow\varnothing$
  \ELSE
    \STATE Construct $S^{(0)},\ldots,S^{(M)}$ greedily using Eq.~\eqref{eq:coverage}
    \IF{$F_k(S^{(M)})=0$}
      \STATE $m_k^\star\leftarrow0$, $S_k\leftarrow\varnothing$
    \ELSE
      \STATE Select $m_k^\star$ using Eq.~\eqref{eq:elbow}
      \STATE $S_k\leftarrow S^{(m_k^\star)}$
    \ENDIF
  \ENDIF
  \STATE Update $c_{k+1}\leftarrow[c_k,z_k]$
  \IF{$m_k^\star>0$}
    \STATE Append $H_v[S_k]$ to $c_{k+1}$ in spatial order
  \ENDIF
  \STATE Probe answer entropy $\mathcal H_k$ from $c_{k+1}$
  \IF{$\mathcal H_k<\delta_{\mathrm{entropy}}$}
    \STATE \textbf{break}
  \ENDIF
\ENDFOR
\RETURN Final answer $y\sim\pi_\theta(\cdot\mid c_{k+1})$
\end{algorithmic}
\end{algorithm}

\subsection{Redundancy-Aware Evidence Selection}

For a nonempty rater set $\mathcal R_k$, define non-negative support and
normalized rater importance for visual token $j$ and rater $i\in\mathcal R_k$ as
\begin{equation}
  e_{ij}=\relu{\bar{\vect t}_i^{\top}\bar{\vect v}_j},\qquad
  w_i=\frac{r_i}{\sum_{\ell\in\mathcal R_k}r_\ell}.
  \label{eq:evidence}
\end{equation}
The value of a selected visual set $S$ is
\begin{equation}
  F_k(S)=\sum_{i\in\mathcal R_k}w_i\max_{j\in S}e_{ij},
  \qquad F_k(\varnothing)=0.
  \label{eq:coverage}
\end{equation}
Each rater contributes according to its best supporting patch, so a
near-duplicate adds little once a strong supporting patch has been selected.
For each rater, maximum support cannot decrease as $S$ grows, while its
marginal gain diminishes as stronger evidence enters the set. A non-negative
weighted sum preserves
these properties, so $F_k$ is monotone and submodular. For any fixed budget
$m$, greedy selection achieves the standard $(1-1/e)$ approximation for
maximizing $F_k$ under $|S|\le m$~\cite{fujishige2005submodular}.
Let $M\in\{2,\ldots,N\}$ be the per-step cap on reinjected visual tokens.
A single greedy pass constructs the nested
prefixes $S^{(1)}\subset\cdots\subset S^{(M)}$ by repeatedly adding the token
with maximum marginal gain.

\subsection{Dynamic Evidence Allocation}

The greedy prefixes provide coverage values for every candidate budget in one
pass. If $\mathcal R_k=\varnothing$, we set $m_k^\star=0$ without constructing
them. Otherwise, let $S^{(0)}=\varnothing$ and $C(0)=0$. If
$F_k(S^{(M)})=0$, we also set $m_k^\star=0$; for positive coverage, define
$C(m)=F_k(S^{(m)})/F_k(S^{(M)})$ for $m>0$ and choose
\begin{equation}
  m_k^{\star}=\arg\max_{0\le m\le M}
  \left(C(m)-\frac{m}{M}\right),
  \label{eq:elbow}
\end{equation}
breaking ties toward the smaller set. Equation~\eqref{eq:elbow} is a
computable surrogate for Eq.~\eqref{eq:idealallocation}: $C(m)$ uses relative
coverage in place of unknown grounding utility, while $m/M$ penalizes
normalized token use rather than measured latency or an estimate of
$\lambda_k$. Geometrically, it finds the largest gap above the diagonal from
$(0,0)$ to $(M,1)$. Before this point, normalized marginal coverage exceeds
the token penalty $1/M$; afterward, it does not. The budget thus follows the
coverage curve rather than a fixed fraction. Let
$\Delta_m=F_k(S^{(m)})-F_k(S^{(m-1)})$. Submodularity gives
$\Delta_1\ge\cdots\ge\Delta_M$. Unless these gains are all equal,
$\Delta_1>F_k(S^{(M)})/M$, hence $C(1)>1/M$ and Eq.~\eqref{eq:elbow} selects a
positive budget. Zero is possible only for empty raters, zero coverage, or
equal gains; this is not a general skip decision. Budgets are set independently
at each step, without a dataset-specific gain threshold.

\begin{samepage}
\noindent\textbf{Scale-free allocation.} With $\mathcal R_k$ and $w_i$ fixed,
multiplying all support scores $e_{ij}$
by a positive constant preserves the greedy order and scales $F_k$ uniformly.
Consequently, $C(m)$ and Eq.~\eqref{eq:elbow} are unchanged: allocation depends
on the \emph{shape} of the coverage curve rather than the absolute support
scale. This invariance is specific to allocation; rescaling affinities before
the softmax can change the raters and their weights.
\end{samepage}

\noindent\textbf{Reinjection and stopping.} The selected projected embeddings
are ordered by their original visual
positions and reinserted into the reasoning context. The original image block
remains unchanged; \method adds only the selected evidence for the next
reasoning segment. Following VisRef~\cite{ghosal2026visref}, we define
$p_k(y)=\pi_\theta(y\mid c_{k+1})$ as the predictive distribution over final
answers at the current step and compute its entropy as
$\mathcal H_k=-\sum_y p_k(y)\log p_k(y)$. We stop when
$\mathcal H_k<\delta_{\mathrm{entropy}}$ or after a maximum of
$K_{\max}$ reasoning steps.

\subsection{Complexity Analysis}

Let $R=|\mathcal R_k|$. Computing similarities between the $N$ image tokens
and $L$ reasoning tokens takes $O(NLd)$ time. Selecting all $M$ greedy prefixes
takes $O(MNR)$ time and $O(NL+NR)$ working memory. Their recorded coverage
values then give the budget in one $O(M)$ scan, without repeating selection
for each candidate size.

By comparison, explicitly comparing all pairs of image tokens takes
$O(N^2d)$ time and $O(N^2)$ memory. \method avoids storing these pairwise
similarities: it scores image tokens against the $R$ selected raters and
chooses the budget during the same greedy pass. The overall memory saving
depends on $R$ and $L$ relative to $N$.

\section{Experiments}

\subsection{Experimental Setup}

We evaluate \method on MathVista testmini (1,000 problems), MathVision
(304 competition-style problems), and MM-Star (1,500 vision-dependent
questions)~\cite{lu2024mathvista,wang2024measuring,chen2024we}, using InternVL3.5-8B,
Qwen3-VL-8B-Thinking (Qwen3-VL-8B), and SAIL-VL2-8B-Thinking (SAIL-VL2-8B) in reasoning mode~\cite{wang2025internvl3,bai2025qwen3,yin2025sail}. Baselines include Standard
Thinking (ST), Textual Self-Reflection (TSR), and
VisRef~\cite{ghosal2026visref}. Unless stated otherwise, we set
$K_{\max}=10$, stop when answer entropy falls below
$\delta_{\mathrm{entropy}}=0.25$, and cap visual evidence at
$M=\lfloor0.3N\rfloor$. Accuracy is computed by matching the final prediction
against the ground truth.

\begin{table}[t]
\centering
\caption{\textbf{Accuracy (\%) across models and benchmarks.}
We compare \method with ST, TSR, and VisRef~\cite{ghosal2026visref}.}
\label{tab:main}
\small
\newcommand{\accgain}[2]{\best{#1}\,\textcolor{ratergreen}{\footnotesize(+{#2})}}
\setlength{\tabcolsep}{4pt}
\renewcommand{\arraystretch}{1.13}
\resizebox{\columnwidth}{!}{%
\begin{tabular}{@{}l|l|ccc@{}}
\toprule
Model & Method & \textbf{MathVision} & \textbf{MathVista} & \textbf{MM-Star} \\
\midrule
\multirow{4}{*}{InternVL3.5-8B}
 & ST (Baseline) & 39.2 & 68.1 & 57.2 \\
 & TSR & 40.1 & 73.9 & 58.3 \\
 & VisRef & 44.6 & 79.3 & 63.1 \\
\rowcolor{rowgray}
 & \textbf{EviScale (Ours)} & \accgain{47.0}{2.4} & \accgain{79.4}{0.1}
           & \accgain{67.8}{4.7} \\
\midrule
\multirow{4}{*}{Qwen3-VL-8B}
 & ST (Baseline) & 53.8 & 74.1 & 66.5 \\
 & TSR & 54.3 & 74.2 & 65.9 \\
 & VisRef & 56.6 & 77.1 & 69.1 \\
\rowcolor{rowgray}
 & \textbf{EviScale (Ours)} & \accgain{57.2}{0.6} & \accgain{78.6}{1.5}
           & \accgain{69.2}{0.1} \\
\midrule
\multirow{4}{*}{SAIL-VL2-8B}
 & ST (Baseline) & 29.8 & 73.1 & 47.7 \\
 & TSR & 31.9 & 73.8 & 48.9 \\
 & VisRef & 37.3 & 78.2 & 55.3 \\
\rowcolor{rowgray}
 & \textbf{EviScale (Ours)} & \accgain{39.5}{2.2} & \accgain{78.4}{0.2}
           & \accgain{63.9}{8.6} \\
\bottomrule
\end{tabular}
}
\end{table}

\subsection{Main Results}

Table~\ref{tab:main} compares \method with ST, TSR, and VisRef on three visual reasoning benchmarks and three MLRMs. \method achieves the highest accuracy on all nine combinations of models and benchmarks, with average absolute accuracy gains of $7.9\%$ and $6.6\%$ over ST and TSR, respectively. Although TSR benefits from additional textual reasoning, it remains below visual-refocusing methods, showing that language-side computation alone cannot reliably maintain grounding during extended reasoning.

Compared with the visual-refocusing method VisRef, \method achieves an average
absolute accuracy gain of $2.3\%$. Its largest gains on InternVL3.5-8B,
Qwen3-VL-8B, and SAIL-VL2-8B are $4.7\%$, $1.5\%$, and $8.6\%$,
respectively. The largest overall improvement occurs on MM-Star with
SAIL-VL2-8B, where accuracy increases from $55.3\%$ to $63.9\%$. However, on
MathVista with InternVL3.5-8B and SAIL-VL2-8B, and on MM-Star with Qwen3-VL-8B,
\method improves accuracy by only $0.1\%$--$0.2\%$, indicating that further
adjusting the visual tokens provides limited additional accuracy in these
cases. Nevertheless, \method substantially reduces redundant visual input while
preserving performance. For example, in the efficiency comparison on
MathVista, \method improves accuracy from $79.3\%$ to $79.4\%$
while reducing the mean per-step reinjection ratio from $30.0\%$ to $2.18\%$. A detailed
comparison is provided in the next section.

\begin{table}[t]
\centering
\caption{\textbf{Accuracy and mean per-step reinjection ratio on
InternVL3.5-8B.}}
\label{tab:controlled}
\footnotesize
\setlength{\tabcolsep}{3pt}
\renewcommand{\arraystretch}{1.1}
\begin{tabular}{@{}llrrrr@{}}
\toprule
Dataset & Method & Acc. & $\Delta$ Acc. & Ratio & $\Delta$ Ratio \\
\midrule
\multirow{2}{*}{MathVision}
 & VisRef & 44.6 & -- & 30.00 & -- \\
 & \cellcolor{rowgray}\textbf{EviScale}
 & \cellcolor{rowgray}\best{47.0}
 & \cellcolor{rowgray}\textcolor{ratergreen}{+2.4}
 & \cellcolor{rowgray}\best{1.48}
 & \cellcolor{rowgray}\textcolor{ratergreen}{$-28.52$} \\
\midrule
\multirow{2}{*}{MathVista}
 & VisRef & 79.3 & -- & 30.00 & -- \\
 & \cellcolor{rowgray}\textbf{EviScale}
 & \cellcolor{rowgray}\best{79.4}
 & \cellcolor{rowgray}\textcolor{ratergreen}{+0.1}
 & \cellcolor{rowgray}\best{2.18}
 & \cellcolor{rowgray}\textcolor{ratergreen}{$-27.82$} \\
\midrule
\multirow{2}{*}{MM-Star}
 & VisRef & 63.1 & -- & 30.00 & -- \\
 & \cellcolor{rowgray}\textbf{EviScale}
 & \cellcolor{rowgray}\best{67.8}
 & \cellcolor{rowgray}\textcolor{ratergreen}{+4.7}
 & \cellcolor{rowgray}\best{2.71}
 & \cellcolor{rowgray}\textcolor{ratergreen}{$-27.29$} \\
\bottomrule
\end{tabular}
\end{table}

These results show that although VisRef already reintroduces semantically
relevant visual tokens, the effectiveness of visual refocusing depends not only
on revisiting the image, but also on how the visual evidence is allocated.
\method dynamically adjusts both the content and quantity of evidence according
to the current reasoning state, avoiding the uniform visual-demand assumption
imposed by a fixed budget and reinjecting only the evidence required by the
current reasoning state. Its improvements with all three models on all three
benchmarks suggest that the same selection rule is useful across different
architectures and visual reasoning tasks.

\begin{figure}[t]
  \centering
  \includegraphics[width=\columnwidth]{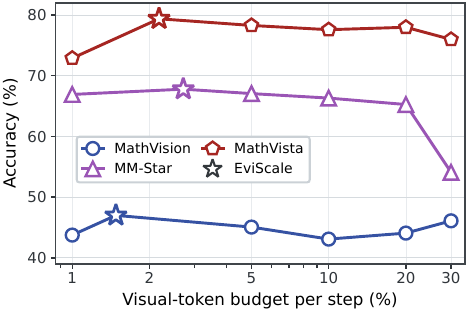}
  \caption{\textbf{Accuracy versus visual-token budget on InternVL3.5-8B.}}
  \label{fig:fixed-budget-control}
\end{figure}

\subsection{Effectiveness of Dynamic Evidence Allocation}
\label{sec:tradeoff}

Figure~\ref{fig:fixed-budget-control} compares adaptive allocation against
fixed per-step budgets from $1\%$ to $30\%$ using the same rater-guided selector. \method achieves the highest accuracy
on MathVision, MathVista, and MM-Star: $47.0\%$, $79.4\%$, and $67.8\%$,
respectively. Its mean per-step reinjection ratios are only $1.48\%$, $2.18\%$,
and $2.71\%$. Even against the fixed $5\%$ setting, \method achieves higher
accuracy on all three benchmarks; the fixed-budget results are $45.1\%$,
$78.3\%$, and $67.1\%$, respectively. Increasing a fixed budget does not
always help either: MM-Star accuracy drops from $67.1\%$ at $5\%$ to
$54.1\%$ at $30\%$. The best fixed ratio also differs across benchmarks.
These comparisons show the value
of adaptive budgeting: \method adjusts evidence scale to each reasoning
state, achieving higher accuracy with a lower mean reinjection ratio.

For the comparison in Table~\ref{tab:controlled}, we define the mean per-step
reinjection ratio as
\begin{equation}
  \overline B_{\mathrm{step}}
  =\frac{1}{|\mathcal D|}\sum_{x\in\mathcal D}
  \frac{1}{K_x}\sum_{k=1}^{K_x}\frac{m_{x,k}}{N_x},
  \label{eq:avg-budget}
\end{equation}
where $K_x$ is the number of steps for sample $x$,
$m_{x,k}$ is the visual-token budget at step $k$, and $N_x$ is the number
of available visual tokens. Averaging within each trace gives samples equal weight. VisRef
reinjects $\lfloor0.3N\rfloor$ visual tokens per step, yielding an
approximately $30\%$ mean per-step ratio. Under the same cap,
\method selects fewer patches as coverage gains diminish. Its lower
measured ratio thus reflects fewer reinjected tokens, not a lower cap. On MathVision, MathVista, and MM-Star, \method's
accuracy gains over VisRef are $2.4\%$, $0.1\%$, and $4.7\%$, while its mean
per-step reinjection ratios decrease by $28.52\%$, $27.82\%$, and $27.29\%$,
respectively. Overall, \method reduces the mean per-step reinjection ratio
by $91.0\%$--$95.1\%$, yielding $11.1\times$--$20.3\times$ smaller
evidence sets per step.

\subsection{How Does EviScale Allocate Visual Evidence?}

\begin{figure}[t]
  \centering
  \includegraphics[width=0.94\columnwidth]{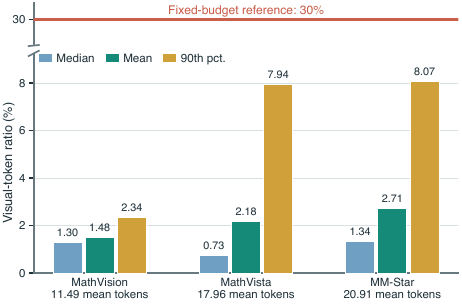}
  \caption{\textbf{Dynamic visual budgets on InternVL3.5-8B.}}
  \label{fig:budget}
\end{figure}

Figure~\ref{fig:budget} shows how \method allocates visual tokens across
samples with InternVL3.5-8B. On MathVision, MathVista, and MM-Star, the
medians of each sample's mean per-step budget are $1.30\%$, $0.73\%$, and
$1.34\%$; the corresponding 90th percentiles are $2.34\%$, $7.94\%$, and
$8.07\%$. On MM-Star, 901 of 1,500 samples average below $2\%$ per step,
and none exceeds $20\%$. Thus, most samples use far less than the $30\%$
cap, while a smaller group receives larger evidence sets. This distribution
clarifies the fixed-budget comparison in Figure~\ref{fig:fixed-budget-control}:
by varying the evidence scale across samples, \method maintains a low mean
token ratio while outperforming every tested fixed budget.

\begin{table}[t]
\centering
\caption{\textbf{Visual-token use over complete MM-Star traces
(InternVL3.5-8B).} Samples are grouped by the number of executed steps.
For each sample, Step (\%) averages the fraction of available visual tokens
reinjected at each step, while Cumulative (\%) sums that fraction across steps.}
\label{tab:trace-usage}
\footnotesize
\setlength{\tabcolsep}{5pt}
\begin{tabular}{@{}lrrr@{}}
\toprule
Steps & Samples & Step (\%) & Cumulative (\%) \\
\midrule
1 & 1,223 & 2.22 & 2.22 \\
2--3 & 156 & 4.21 & 9.86 \\
4--6 & 66 & 5.31 & 26.21 \\
7--10 & 55 & 6.30 & 57.88 \\
\bottomrule
\end{tabular}
\end{table}

Moreover, per-step ratios alone do not capture the cost of reinjecting evidence across
multiple reasoning steps. We therefore measure cumulative use over all 1,500
MM-Star traces and group samples by executed steps in
Table~\ref{tab:trace-usage}. Most samples (1,223) stop after one step and
reinject $2.22\%$ of the available visual tokens in total. The 55 samples
lasting seven to ten steps average $6.30\%$ per step and $57.88\%$
cumulatively. The cumulative ratio averages about $6.1\%$ across all
samples, showing that sparse selection keeps full-trace token cost low.
Longer traces form a tail of higher use, but these groups contain
different samples and do not imply within-trace budget growth.

\subsection{Ablation Study}

Table~\ref{tab:ablation} analyzes the impact of three key design
choices in \method on InternVL3.5-8B.

\noindent(1) \textit{Does the dynamic budget rule matter?}
We retain the visual raters and evidence selector but remove the dynamic
budget rule, allowing selection to continue within the preset budget cap.
Average accuracy drops markedly from $64.7\%$ to $58.7\%$, a $6.0\%$
loss; MM-Star shows the largest drop of $13.7\%$. Because the
selector is unchanged, the result suggests that relevant patches are not
necessarily better in greater numbers. Continuing after coverage gains
diminish can add redundant evidence that interferes with later reasoning.
The budget rule thus affects prediction accuracy as well as token use.

\noindent(2) \textit{Do rater weights matter?}
We keep the same set of visual raters but give each one equal influence
when selecting image patches, instead of weighting them by their visual
response. Average accuracy falls by $5.6\%$, from $64.7\%$ to
$59.1\%$; MM-Star alone drops by $13.3\%$. Thus, visual response
scores do more than determine which reasoning tokens become raters: they
also help the selector prioritize the cues that need image support.
The corresponding losses on MathVision and MathVista are $0.6\%$ and
$2.9\%$, so the effect is not confined to MM-Star.

\noindent(3) \textit{Is redundancy-aware selection necessary?}
We replace selection by marginal coverage gain with a ranking based only
on the weighted image--text similarity between each image patch and the
visual raters. Average accuracy falls to $59.1\%$, with the largest
drop on MM-Star ($13.1\%$), compared with $0.7\%$ and $3.1\%$
on MathVision and MathVista. Under this ranking, a patch remains
highly scored even when a selected patch already supports the same cue.
The loss therefore supports selecting complementary evidence rather than
repeatedly rewarding similar patches.

\subsection{Efficiency Analysis}
\label{sec:efficiency}

\begin{table}[t]
\centering
\caption{\textbf{Ablation study on InternVL3.5-8B.}}
\label{tab:ablation}
\small
\setlength{\tabcolsep}{3.2pt}
\resizebox{\columnwidth}{!}{%
\begin{tabular}{lcccc}
\toprule
Variant & MathVision & MathVista & MM-Star & Avg. \\
\midrule
\rowcolor{rowgray}
\textbf{EviScale} & \best{47.0} & \best{79.4} & \best{67.8} & \best{64.7} \\
\midrule
w/o dynamic budget & 46.1 & 76.0 & 54.1 & 58.7 \\
w/o rater weighting & 46.4 & 76.5 & 54.5 & 59.1 \\
w/o redundancy awareness & 46.3 & 76.3 & 54.7 & 59.1 \\
\bottomrule
\end{tabular}
}
\end{table}

\begin{table}[t]
\centering
\caption{\textbf{Efficiency analysis of \method.} Results use 150 matched
MM-Star examples with InternVL3.5-8B. Steps gives executed refocusing
rounds; Tokens (\%) is cumulative reinjected visual tokens relative to
available visual tokens. Time (s) is end-to-end time per question,
Select (s) is total evidence-selection time per question, and Mem. (GiB)
is peak allocated GPU memory.}
\label{tab:efficiency}
\footnotesize
\setlength{\tabcolsep}{2.7pt}
\begin{tabular}{lrrrrr}
\toprule
Method & Steps & Tokens (\%) & Time (s) & Select (s) & Mem. (GiB) \\
\midrule
VisRef & 1.91 & 57.25 & 20.00 & 0.123 & 16.75 \\
\rowcolor{rowgray}
\textbf{EviScale} & 1.69 & 6.15 & 16.18 & 0.004 & 16.58 \\
\bottomrule
\end{tabular}
\end{table}

\begin{figure}[t]
  \centering
  \includegraphics[width=\columnwidth]{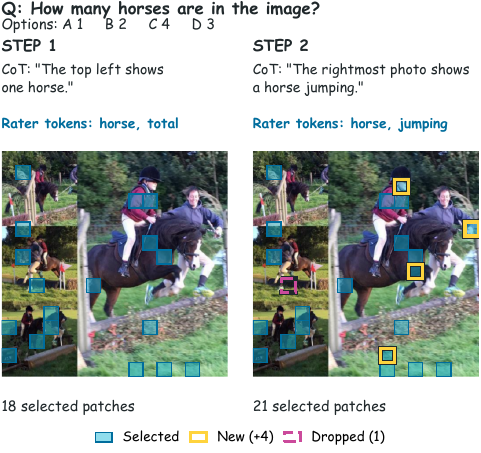}
  \caption{\textbf{Qualitative example of visual rater tokens and selected
  image patches across reasoning steps.} CoT texts show representative excerpts
  from each step.}
  \label{fig:rater-steps}
  \medskip
  \captionof{table}{\textbf{Visual raters and reinjection budgets across
  reasoning traces.}}
  \label{tab:rater-budget}
  \small
  \setlength{\tabcolsep}{5.0pt}
  \begin{tabular}{lrrrr}
  \toprule
  Quartile & Samples & Raters (\%) & Budget (\%) & Steps \\
  \midrule
  Q1 & 374 & 29.7 & 1.31 & 1.16 \\
  Q2 & 376 & 35.7 & 1.82 & 1.32 \\
  Q3 & 375 & 42.2 & 3.05 & 1.68 \\
  Q4 & 375 & 51.2 & 4.66 & 2.27 \\
  \bottomrule
  \end{tabular}
\end{figure}

\begin{figure}[t]
  \centering
  \includegraphics[width=\columnwidth]{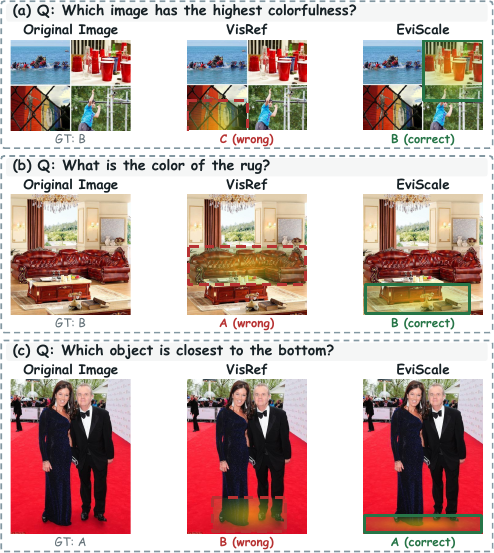}
  \caption{\textbf{Qualitative comparisons of VisRef and \method
  on MM-Star.} The selected-evidence heatmaps show that \method focuses on
  task-relevant evidence and corrects VisRef's fixed-budget predictions.}
  \label{fig:case}
\end{figure}

To test whether sparse visual reinjection improves practical efficiency,
we measure cumulative token use and end-to-end latency with
InternVL3.5-8B on 150 MM-Star questions. Table~\ref{tab:efficiency}
shows that, versus fixed-budget VisRef, \method cuts the mean
per-question cumulative reinjection ratio from $57.25\%$ to $6.15\%$
($89.3\%$) and per-question latency from $20.00$ to $16.18$ seconds
($19.1\%$). Its visual-rater-guided greedy coverage selector takes
only $0.004$ seconds of total selection time per question, versus
$0.123$ seconds for VisRef's DPP selector, while peak GPU memory
changes little. Mean rounds also drop from $1.91$ to $1.69$, reducing
repeated evidence selection and generation. Thus, smaller evidence
sets and shorter traces effectively lower token use and measured
latency even after accounting for selection overhead.

\subsection{Why Is the Visual Rater Signal Effective?}

Table~\ref{tab:rater-budget} groups 1,500 MM-Star traces by the proportion
of reasoning tokens selected as visual raters. From Q1 to Q4, this
proportion rises from $29.7\%$ to $51.2\%$, while the mean per-step
budget increases from $1.31\%$ to $4.66\%$ and the average number of
reasoning steps from $1.16$ to $2.27$. The sample-level Spearman
correlation between rater proportion and budget is $0.536$. Thus,
traces with more visual raters tend to receive larger evidence budgets,
while those with fewer raters retain sparse reinjection. This shows how
\method varies visual-token use across reasoning traces.

To illustrate the role of visual raters, Figure~\ref{fig:rater-steps}
shows two steps of a reasoning trace. At step 1, the raters ``horse''
and ``total'' reflect a counting task. When the reasoning turns to a
jumping horse at step 2, ``jumping'' enters the rater set, and the
selected patches change from 18 to 21 (four added and one removed).
Both the raters and the selected visual evidence thus evolve with the
reasoning content, providing qualitative support for rater-guided
evidence selection.

\subsection{Qualitative Analysis}

Figure~\ref{fig:case} contrasts the selected-evidence heatmaps of VisRef
and \method on three MM-Star cases. A fixed budget can
preserve salient regions unrelated to the queried property,
causing VisRef to reinforce plausible but incorrect evidence.
\method stops after task-critical evidence is covered, avoids
amplifying these distractors, and answers all three cases correctly.
Thus, its efficiency gain comes from more targeted
evidence rather than merely fewer visual tokens.

\section{Conclusion}

We have proposed \method, a training-free dynamic visual
evidence scaling framework designed to improve the accuracy and efficiency of
multimodal test-time reasoning. \method adaptively reinjects visual evidence
according to the current reasoning state, maintaining grounding while reducing
redundant or distracting information. We also observe encouraging results on
three popular visual reasoning benchmarks: \method consistently outperforms
existing test-time scaling methods while substantially reducing visual-token reinjection and measured end-to-end latency.

\section*{Acknowledgements}

This paper uses the MathVista (\url{https://github.com/lupantech/MathVista}), MathVision (\url{https://github.com/mathllm/MATH-V}), and MMStar (\url{https://github.com/MMStar-Benchmark/MMStar}) datasets. The authors confirm that all three datasets were used in this work solely for non-commercial academic research.

{\small
\bibliographystyle{ieeenat_fullname}
\bibliography{references}
}
\end{document}